\documentclass[11pt]{article}
\usepackage{paperstyle}
\usepackage{tikz}
\newtheorem{theorem}{Theorem}
\newtheorem{proposition}{Proposition}
\newcommand{\R}{\mathbb R}
\newcommand{\F}{\mathcal F}
\newcommand{\eps}{\varepsilon}
\newcommand{\Lip}{\operatorname{Lip}}
\newcommand{\id}{\operatorname{id}}
\newcommand{\polylog}{\operatorname{polylog}}

\title{Transformation Paths in Residual Networks and Neural Flows}
\renewcommand{\runningtitle}{Transformation Paths}
\author{Bingjun Guo}
\date{}

\begin{document}
\maketitle

\begin{abstract}
A residual layer and an Euler step in a neural flow both add a
displacement to the current state. An extra step can introduce a new
transformation or follow the same dynamics more closely. We study
these two uses of depth by asking a single network, called repeatedly,
to reproduce the maps from inputs to states at every depth of a
residual network. For $L$ layers generated by bounded, compactly
supported fields in dimension $d$ that are Lipschitz in time with
spatial regularity $s\in\{1,2\}$, the optimal worst-case description
length for uniform path error $\varepsilon$ on sufficiently fine dyadic grids
scales as $\varepsilon^{-\beta}$ up to logarithmic factors, where
$\beta=\max\{d/s,(1+d/s)/2\}$. Our shared ReLU network advances
from the current state and time in
$O(\varepsilon^{-\beta}\operatorname{polylog}(L/\varepsilon))$ scalar operations per call.
With one call per linear segment on the grid, the optimal worst-case
call count is $\Theta(\varepsilon^{-1/2})$. We also give a condition for
stable propagation through many residual layers and show how paired
states can reveal a simpler rule for a whole sequence.
\end{abstract}

\section{Residual layers and flow steps along a common path}

A residual layer and an Euler step in a neural flow look much alike
\citep{he2016deep,chen2018neural}. Both add an increment to the
current state,
\[
 x_{k+1}=x_k+r_k(x_k),\qquad
 y_{j+1}=y_j+h_j g(y_j,t_j).
\]
The residual branch gives a displacement directly. The flow network
gives a velocity, which the Euler solver multiplies by the step
length $h_j$. The exact flow integrates the velocity along the trajectory.

An extra residual layer can supply another transformation. It can
also help divide a fixed transformation into smaller updates, just
as a flow solver can double its step count by halving the step length
with all network weights fixed. Layer count alone leaves these two
uses of depth unresolved.

\paragraph{A common path.}
To separate these possibilities, we ask one network, called repeatedly,
to reproduce the intermediate maps of a residual network. The
\emph{prefix map} $\Phi_k$ takes an input $a$ to its state after $k$
residual layers. The \emph{transformation path}
$(\Phi_0,\ldots,\Phi_L)$ starts at $\Phi_0=\id$ and gives a trajectory
for every input. Two paths with the same final map can differ halfway
through. Keeping the path lets us choose where to read the state later.

\paragraph{Continuing from the current state.}
At depth $i$ the shared network receives only $y=\Phi_i(a)$ and time
$i/L$. If the prefix maps are invertible on their images, we can
recover $a$ and apply $\Phi_j$. These \emph{relative transformations}
compose on reachable states,
\begin{equation}
 T_{i,j}=\Phi_j\circ\Phi_i^{-1},\qquad
 T_{j,k}\circ T_{i,j}=T_{i,k}\quad(i\le j\le k).
 \label{eq:compose}
\end{equation}
Even a uniformly accurate approximation can lose invertibility.
We construct approximations with stable inverses to control the
accumulation of errors over successive calls.

\paragraph{What depth measures.}
The common update form alone imposes no smoothness across layers.
Our bounds concern residual layers sampled from a regular field.
We compare the bits needed to describe the final map, the path and
the sampled field.
We also bound the work per call and the number of calls. The same
network can advance by one layer or span several in a call.
We then study how identity shortcuts can keep state gradients stable
through many layers. As an application to levels of abstraction,
we ask when a learner can follow a whole sequence from fewer coordinates.

\clearpage
\section{Changing a path and changing its resolution}
\label{sec:resolution}

Two residual layers with displacements $U_1$ and $U_2$ have joint
displacement
\[
 (\id+U_2)\circ(\id+U_1)(x)-x
      = U_1(x)+U_2\bigl(x+U_1(x)\bigr).
\]
The second layer acts on the state the first one produces.
It can undo a change that a later task needs to measure between layers.

\subsection{What a fixed readout can distinguish}

We can see what the endpoint leaves unspecified by comparing two
scalar paths indexed by normalized depth $t\in[0,1]$,
\begin{equation}
 P_t(a)=a+t(1-t),\qquad Q_t(a)=a .
 \label{eq:twopaths}
\end{equation}
Both end at the identity. At $t=1/2$ their values differ by $1/4$
for every input. On the grid $0,1/2,1$ the two residual increments
for $P$ are $1/4$ and $-1/4$. On a grid of spacing $h$, the increment
from $P_t$ to $P_{t+h}$ is $h(1-2t-h)$.

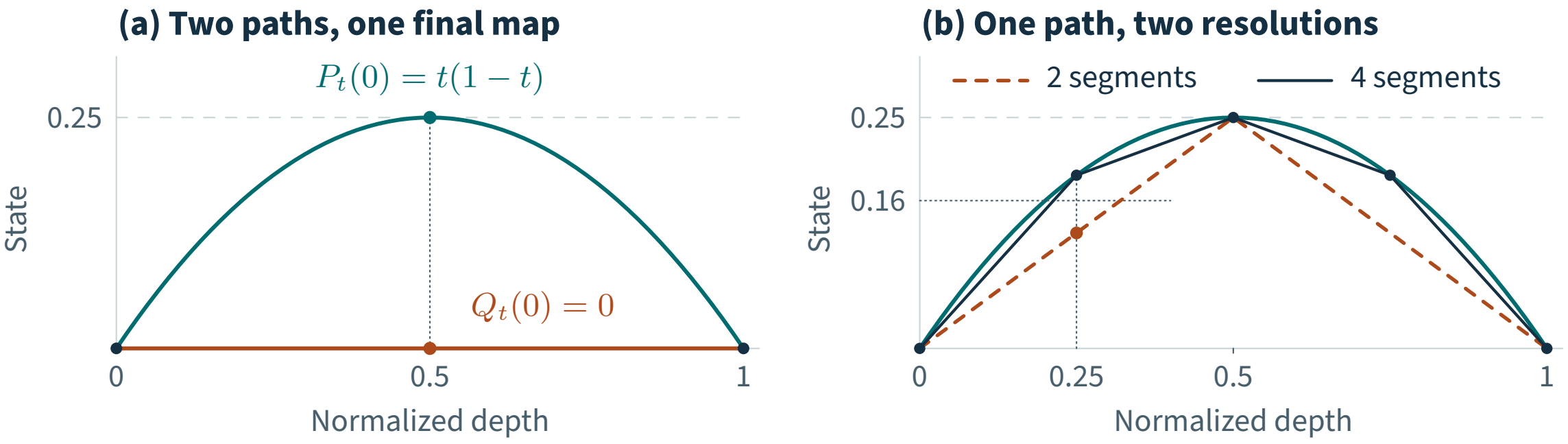
\begin{figure}[ht]
\centering
\begin{tikzpicture}[font=\small\sffamily, text=Ink, line join=round, line cap=round]
  \definecolor{Ochre}{HTML}{AD4A1B}
  \foreach \offset in {0,7.75}{
    \begin{scope}[xshift=\offset cm,x=6.05cm,y=8.9cm]
      \draw[Hairline] (0,0)--(1.025,0) (0,0)--(0,.316);
      \foreach \t/\name in {0/0,.5/0.5,1/1}{
        \draw[Slate] (\t,-.005)--(\t,0);
        \node[below,text=Slate,font=\sffamily\footnotesize] at (\t,-.003) {\name};
      }
      \draw[Hairline,dashed] (0,.25)--(1,.25);
      \node[left,text=Slate,font=\sffamily\footnotesize] at (0,.25) {0.25};
      \node[rotate=90,text=Slate,font=\sffamily\footnotesize] at (-.16,.14) {State};
      \node[below,text=Slate,font=\sffamily\footnotesize] at (.5,-.05) {Normalized depth};
      \draw[Teal,line width=1.1pt,domain=0:1,samples=61] plot (\x,{\x*(1-\x)});
    \end{scope}
  }
  \begin{scope}[x=6.05cm,y=8.9cm]
    \node[anchor=west,font=\sffamily\small\bfseries] at (-.02,.35) {(a) Two paths, one final map};
    \draw[Ochre,line width=1.1pt] (0,0)--(1,0);
    \draw[Slate,densely dotted] (.5,0)--(.5,.25);
    \fill[Teal] (.5,.25) circle[radius=1.8pt];
    \fill[Ochre] (.5,0) circle[radius=1.8pt];
    \fill[Ink] (0,0) circle[radius=1.6pt] (1,0) circle[radius=1.6pt];
    \node[text=Teal,font=\footnotesize] at (.5,.292) {$P_t(0)=t(1-t)$};
    \node[text=Ochre,font=\footnotesize] at (.68,.044) {$Q_t(0)=0$};
  \end{scope}
  \begin{scope}[xshift=7.75cm,x=6.05cm,y=8.9cm]
    \node[anchor=west,font=\sffamily\small\bfseries] at (-.02,.35) {(b) One path, two resolutions};
    \draw[Slate,densely dotted] (0,.16)--(.40,.16) (.25,0)--(.25,.1875);
    \node[left,text=Slate,font=\sffamily\footnotesize] at (0,.16) {0.16};
    \node[below,text=Slate,font=\sffamily\footnotesize] at (.25,-.003) {0.25};
    \draw[Ochre,line width=1pt,dashed] (0,0)--(.5,.25)--(1,0);
    \draw[Ink, line width=.8pt] (0,0)--(.25,.1875)--(.5,.25)--(.75,.1875)--(1,0);
    \foreach \t in {0,.25,.5,.75,1}{\fill[Ink] (\t,{\t*(1-\t)}) circle[radius=1.55pt];}
    \fill[Ochre] (.25,.125) circle[radius=1.75pt];
    \draw[Ochre,line width=1pt,dashed] (.055,.29)--(.172,.29);
    \node[right,font=\sffamily\footnotesize] at (.18,.29) {2 segments};
    \draw[Ink, line width=.8pt] (.54,.29)--(.657,.29);
    \node[right,font=\sffamily\footnotesize] at (.665,.29) {4 segments};
  \end{scope}
\end{tikzpicture}
\caption{States for input $a=0$. In (a) both paths finish at zero.
In (b) the samples all come from $P_t$. At depth $1/4$, two segments
give $1/8$ and four give the exact value $3/16$. A decision at threshold
$0.16$ changes. The maximum interpolation error falls from $1/16$ to $1/64$.}
\label{fig:paths}
\end{figure}

For example, the Feature Pyramid Network of \citet{lin2017fpn} reads
four ResNet stages. Permuting channels at one stage and undoing the
permutation at the next preserves the final features but changes
the order of the inputs to one detector branch.

More generally, let $g_t$ be
invertible at each depth. If a second process takes $g_s x$ to
$g_t T_{s,t}(x)$, then
\begin{equation}
 T'_{s,t}\circ g_s=g_t\circ T_{s,t},\qquad
 T'_{t,v}\circ T'_{s,t}=g_v\circ T_{s,v}\circ g_s^{-1}.
 \label{eq:pathchange}
\end{equation}
The factors $g_t^{-1}g_t$ cancel. For network layers $f_1,f_2$ we can
replace them by $g\circ f_1$ and $f_2\circ g^{-1}$ whenever the
architecture permits both replacements. A readout $r$ between the
layers keeps its value if we change it to $r\circ g^{-1}$. A fixed
readout can distinguish the paths if it is sensitive to $g$.

\subsection{Sampling a bend in the path}

At $t=1/4$ in Figure~\ref{fig:paths}b, subdividing the first chord
always gives $1/8$. Sampling the path itself gives $3/16$. The
threshold $0.16$ lies between these values, so the source of the
extra point determines the decision.

The translations in panel~a act on all of space. A similar ambiguity
arises for the compactly supported fields of Section~\ref{sec:information}.
For instance, take a smooth field supported inside $[-1,1]^d$ and
constant and nonzero near the origin. Multiply it by a triangular
pulse on $[0,1/2]$, zero at both ends and elsewhere, and scale it
down to meet the bounds. We can compare this field with one in
which the pulse starts $1/2$ later. On a dyadic grid
with $L\ge4$ the same nonidentity layers occur in the same order,
so the two final maps agree exactly. Only the first path has moved
the origin by halfway.

\clearpage
\section{The information in a path}\label{sec:information}
\subsection{Two ways to advance a state}
We compare layer-specific displacements with repeated calls to one
network on a common grid. Take $L$ to be a power of two, $h=1/L$ and
$t_k=kh$. Starting from $\Phi_0(a)=y_0(a)=a$, write
\begin{align}
 \Phi_{k+1}(a)&=\Phi_k(a)+h f_{t_k}(\Phi_k(a)),\label{eq:ref}\\
 y_{k+1}(a)&=y_k(a)+h g(y_k(a),t_k).\label{eq:exec}
\end{align}
In~\eqref{eq:ref} each layer of the reference network has its own function
$f_{t_k}=f(\cdot,t_k)$. In~\eqref{eq:exec} we call the same network $g$
at every step. It receives only the current state and time.

Fix a dimension $d\ge1$ and a spatial regularity order $s\in\{1,2\}$.
The class $\F_{d,s}$ consists of fields on $\R^d\times[0,1]$ supported
in space on $K=[-1,1]^d$ with
\[
 \|f_t\|_\infty\le1,\qquad \Lip(f_t)\le1,\qquad
 \|f_t-f_v\|_\infty\le|t-v|.
\]
For $s=2$, each $f_t$ also has a Lipschitz Jacobian with $\Lip(Df_t)\le1$.
The uniform norm takes the supremum of Euclidean lengths. At any fixed
state, the displacements of adjacent layers differ by at most $h^2$.
Small updates alone do not imply this regularity in depth
\citep{sander2022discretize}.

\subsection{Three targets for approximation}
A readout may be chosen after encoding. For any state error $v$,
$\sup_{\|u\|=1}|u^\top v|=\|v\|$. Thus keeping every unit linear readout
of the same reconstruction accurate to $\eps$ means requiring
\begin{equation}
 E_{\rm path}=\max_{0\le k\le L}\sup_{a\in K}
 \|y_k(a)-\Phi_k(a)\|\le\eps.
 \label{eq:path}
\end{equation}
Then any $K_0$-Lipschitz readout has error at most $K_0\eps$.
For the final map alone, define $E_{\rm end}$ by keeping only
$k=L$ in~\eqref{eq:path}. A third task asks for the sampled field itself,
\[
 E_{\rm field}=\max_{0\le k<L}\sup_{x\in[-2,2]^d}
 \|g(x,t_k)-f_{t_k}(x)\|\le\eps.
\]
A brief change in velocity can have little effect on position. A
description of the path can then afford to omit detail that a description
of the field must retain.

For each task, fix an encoder and decoder for the class before seeing $f$.
The encoder assigns $f$ a binary string. The decoder uses that string
and the public parameters $(d,s,\eps,L)$ to produce $g$. Let $B$ be the
smallest worst-case string length that meets the error bound for every
$f$ in the class. The decoder may return any evaluator, including a
different rule for each $k$. For the path, $B_{\rm path}^{\rm shared}$ requires
a single finite sparse ReLU network. All choices that
depend on $f$ must be recoverable from the string. The decoder may copy a
weight many times. The string need only encode it once, while the full
network description counts every copy.

Table~\ref{tab:powers} gives the exponents for three cases of the next theorem.

\begin{table}[h!t]
\caption{Powers of $1/\eps$ in the worst-case bit count on sufficiently fine grids.}
\label{tab:powers}
\centering
\begin{tabular*}{.96\linewidth}{@{\extracolsep{\fill}}lccc@{}}
\toprule
Spatial regularity and dimension & Final map & Entire path & Sampled field\\
\midrule
Lipschitz Jacobian, $d=1$ & $1/2$ & $3/4$ & $3/2$\\
Lipschitz Jacobian, $d=2$ & $1$   & $1$   & $2$\\
Lipschitz field, $d=2$    & $2$   & $2$   & $3$\\
\bottomrule
\end{tabular*}
\end{table}

\begin{samepage}
\begin{theorem}[Information and execution]\label{thm:rate}
Fix $d,s$ and let $\beta=\max\{d/s,(1+d/s)/2\}$.
For all sufficiently small $\eps>0$ and dyadic $L\ge C_d\eps^{-1/2}$,
\begin{equation}
 c_d\eps^{-\beta}\le B_{\rm path}\le B_{\rm path}^{\rm shared}
 \le C_d\eps^{-\beta}\polylog(1/\eps).
 \label{eq:rate}
\end{equation}
The upper bound uses $L$ calls to a network of depth
$\polylog(L/\eps)$. Its full sparse description in bits and its number
of scalar operations per call are each at most
$C_d\eps^{-\beta}\polylog(L/\eps)$. For the two other tasks,
\begin{align*}
 B_{\rm end}&=\widetilde\Theta(\eps^{-d/s}) &&\text{for every dyadic }L,\\
 B_{\rm field}&=\widetilde\Theta(\eps^{-(1+d/s)}) &&\text{for dyadic }L\ge C_d/\eps .
\end{align*}
The tilde hides factors polynomial in $\log(1/\eps)$, uniformly in $L$.
\end{theorem}
\end{samepage}

Spatial variation alone accounts for the exponent $d/s$.
Variation across both space and depth contributes $(1+d/s)/2$.
Only when $d<s$ does this second term raise the cost of storing the
path above that of storing the endpoint by a power of $1/\eps$.

\section{Executing a stored path}\label{sec:execute}
To advance from the current state, we can invert one prefix map and
apply the next. Equation~\eqref{eq:compose} suggests a useful feature
of this approach. At each intermediate depth a map and its inverse
cancel, which helps control the accumulation of errors.

Choose equally spaced times $\tau_j=j\delta$ on the grid and let $Q_j$
approximate $\Phi_{\tau_j/h}$. We call these maps \emph{anchors}.
For each input, join successive anchor states by a straight line, as
in Figure~\ref{fig:paths}b. At time $t=\tau_j+\theta\delta$ with
$0\le\theta\le1$, the resulting map is
\begin{equation}
 D_t=(1-\theta)Q_j+\theta Q_{j+1}=(\id+\theta R_j)\circ Q_j,
 \qquad R_j=Q_{j+1}\circ Q_j^{-1}-\id .
 \label{eq:anchors}
\end{equation}
We will arrange that $Q_0=\id$, that the $Q_j$ and their inverses have
uniformly bounded Lipschitz constants, and that $\Lip(R_j)\le1/2$.
Then $D_t$ is invertible with the same kind of uniform bounds. Indeed,
solving $z+\theta R_j(z)=y$ amounts to iterating the contraction
$z\mapsto y-\theta R_j(z)$.

\begin{proposition}[Continuing from the current state]\label{prop:step}
On the interval $[\tau_j,\tau_{j+1})$ set
\[
 g_*(y,t)=\delta^{-1}R_j\bigl((\id+\theta R_j)^{-1}(y)\bigr).
\]
For any $0<\ell\le\tau_{j+1}-t$ we have
\begin{equation}
 y+\ell g_*(y,t)=D_{t+\ell}\circ D_t^{-1}(y).
 \label{eq:step}
\end{equation}
Start from $a$ at time zero. If an evaluator differs from $g_*$ by at
most $\nu$ on the queried states and times, its states stay within
$C\nu$ of $D_t(a)$ through any sequence of such steps up to time one.
\end{proposition}

\begin{proof}
Write $y=D_t(b)$. Inverting the first factor in~\eqref{eq:anchors}
recovers $Q_j(b)$. The velocity is therefore
$(Q_{j+1}(b)-Q_j(b))/\delta$, the slope of the line through those states.
This proves~\eqref{eq:step}. For the approximate trajectory, let
$b_i=D_{t_i}^{-1}(y_i)$ be the input that would have led to $y_i$ on
the exact path. An exact step would leave this input unchanged. A
velocity error of at most $\nu$ moves the next state by at most
$\ell_i\nu$, so the inverse Lipschitz bound gives
$\|b_{i+1}-b_i\|\le C\ell_i\nu$. Sum from $b_0=a$ and apply the forward
bound to obtain the claim.
\end{proof}

Starting at the left anchor, one step of length $\delta$ or $\delta/h$
steps of length $h$ give the same map $Q_{j+1}\circ Q_j^{-1}$ with $g_*$.
A step that crosses an anchor may miss a change of slope.

For the two chords of Figure~\ref{fig:paths}b, the slopes are $1/2$
and $-1/2$. Starting at zero, four Euler steps of lengths
$(1,3,1,3)/8$ visit the midpoint and finish at zero. In the order
$(1,1,3,3)/8$, the third step carries the first slope from $1/4$
to $5/8$. It overshoots by $1/8$, which persists to the end.

\subsection{How many calls suffice}
In Figure~\ref{fig:paths}b the chord on $[s,s+\delta]$ lies below
$P_t(a)$ by $(t-s)(s+\delta-t)$. The maximum error is $\delta^2/4$.
Halving the step cuts the error by a factor of four. A similar bound
holds for our residual networks. From~\eqref{eq:ref},
\[
 \|\Phi_{k+2}-2\Phi_{k+1}+\Phi_k\|_\infty
 \le h\bigl(\|\Phi_{k+1}-\Phi_k\|_\infty+h\bigr)\le2h^2 .
\]
Successive slopes differ by at most $2h$, so each differs from the
mean slope on an interval of length $\delta$ by at most $2\delta$.
Summing the resulting displacement errors gives an interpolation error
of at most $C\delta^2$ between exact anchors.

\begin{proposition}[Linear interpolation]\label{prop:calls}
Under the path assumptions of Theorem~\ref{thm:rate}, the same network
can advance from one anchor to the next in a single call. With
$M=1/\delta\le C_d\eps^{-1/2}$ and $z_0=a$, take
$z_{j+1}=z_j+\delta g(z_j,\tau_j)$. The linear interpolant $\bar z$ of
these states satisfies
\[
 \max_{0\le k\le L}\sup_{a\in K}\|\bar z(t_k,a)-\Phi_k(a)\|\le\eps.
\]
For some reference in the class, any polygon satisfying this bound on
$[0,1]$ needs $M\ge c_d\eps^{-1/2}$ segments, even with arbitrary node
values and arbitrary knots on the original grid.
\end{proposition}

\begin{proof}
Take grid-aligned dyadic $\delta\asymp\sqrt\eps$ with a small enough
constant. The construction below gives anchor error and velocity error
$\nu$ each at most a suitably small multiple of $\eps$. Linear interpolation
passes on at most the larger of its two endpoint errors. Add the bending
error and apply Proposition~\ref{prop:step}.

For the converse, choose a smooth cutoff $\chi$ supported on $K$ and
equal to one near zero. With $c>0$ sufficiently small, $f_t(x)=ct\chi(x)e_1$
belongs to both classes and the trajectory from zero stays on the plateau.
Its first coordinate at grid times is $q(t)=c(t^2-ht)/2$.
If $M\le L/2$, a longest segment $[u,v]$ has length $H\ge1/M\ge2h$.
At the grid point $w$ nearest its midpoint, the gap between the chord
of $q$ and $q(w)$ is $c(w-u)(v-w)/2\ge c(H^2-h^2)/8$. Any line within
$\eps$ at all three points forces the gap to be at most $2\eps$, hence
$M\gtrsim\eps^{-1/2}$. For $M>L/2$ this follows directly from the grid
assumption.
\end{proof}

We can interpolate the intermediate states of a coarse step once
we know its right endpoint. If one call costs $C_g$, the network
uses $MC_g$ operations. An application that needs all the intermediate
states also incurs the $O(Ld)$ cost of writing them out.

\section{Why two powers compete}
\label{sec:proof}
The direction of motion in a small region can encode one bit.
Allowing the direction to change over time lets the same region
encode several bits. These two constructions give the lower bounds
in Theorem~\ref{thm:rate}. For the upper bound we encode displacements
over intervals of different lengths. Constants below may depend on
the fixed dimension.

\subsection{Two families of distinguishable paths}
Place $n\asymp w^{-d}$ disjoint cubes of side $w$ inside $K$. In each,
put a smooth bump $\phi_i$ supported inside the cube and equal to one on
its central half. Rescaling a fixed bump bounds its derivatives of orders
$r=1,2$ by $C_rw^{-r}$. Let $c>0$ be a small fixed constant.

\paragraph{Spatial variation.}
Choose a sign $\sigma_i$ in each cube and set
\[
 f_t(x)=cw^s\sum_i\sigma_i\phi_i(x)e_1 .
\]
This field belongs to $\F_{d,s}$. Starting at the center of a cube, the
state travels a distance $cw^s\le w/4$ and stays on the plateau. Opposite
signs give endpoints $2cw^s$ apart on every grid. Take $w^s\asymp\eps$
with $cw^s>\eps$. A decoder needs distinct descriptions for all $2^n$
choices, since one approximation cannot come within $\eps$ of two of
them. This costs at least $n\gtrsim\eps^{-d/s}$ bits for either endpoints
or paths.

\paragraph{Variation in space and depth.}
A sudden reversal could violate the time Lipschitz bound. Let the
velocity return to zero before each new choice of sign. Divide time into
intervals of length $\rho=w^s$ and choose a sign for each cube in each
interval. Let $\psi$
be a triangular pulse on $[0,1]$ with height one at the midpoint and zero
at each end. On the $j$th interval take
\[
 f_t(x)=c\rho\sum_i\sigma_{ij}\phi_i(x)
           \psi\bigl((t-j\rho)/\rho\bigr)e_1 .
\]
The time Lipschitz constant is at most $2c$. The spatial bounds still
hold, and total travel from a center is at most $c\rho$. Choose dyadic
$\rho\asymp\sqrt\eps$ so $c\rho^2>2\eps$ and $\rho/h$ is even, possible
in the stated grid regime. The Euler sum of each unit pulse, including
the step length, is exactly $\rho/2$. For two arrays, pick a cube where
they differ. At the end of its first differing interval, the two states
from its center are $c\rho^2$ apart. Thus the path needs at least
$n/\rho\asymp\eps^{-(1+d/s)/2}$ bits.

The path records the area of a pulse, of order $\rho^2$. The field
records its height, of order $\rho$, so even shorter pulses are visible.
Take dyadic $\rho\asymp\eps$ with $c\rho>\eps$. For $L\ge C_d/\eps$
we can again make $\rho/h$ even, putting every peak on the grid.
Reading the sign at each peak gives $n/\rho\asymp\eps^{-(1+d/s)}$
independent bits.

\subsection{Storing the effects of intervals}
Since many anchors share the same early steps, we store displacements
over intervals and assemble each anchor by composition. Short intervals
are particularly cheap to describe because their displacements vary
little from input to input.

Let $T_I=\id+U_I$ advance the reference over a grid interval $I$ of length
$\Delta$. The displacement satisfies
\begin{equation}
 \|U_I\|_\infty\le\Delta,\qquad \Lip(U_I)\le e^\Delta-1,\qquad
 \Lip(DU_I)\le C\Delta\quad\text{if }s=2 .
 \label{eq:local}
\end{equation}
Indeed, two states separate by a factor at most $(1+h)^k$ after $k$
steps. Sum the differences in their increments for the second bound.
For $s=2$, let $A_k$ be the Lipschitz constant of the Jacobian of
the first $k$ steps in $I$. By the chain rule,
$A_{k+1}\le(1+h)A_k+h e^{2kh}$. Iterating from $A_0=0$ proves the last bound.

To approximate $U_I$ within $\eta\le\Delta$, use a regular simplicial
mesh of width proportional to $(\eta/\Delta)^{1/s}$ and round nodal values
to multiples of a small constant times $\eta$. Use dyadic spacings and
leave zero boundary values fixed. Extend the interpolant $r_I$ by zero
outside $K$, where $U_I$ also vanishes. For $s=1$, \eqref{eq:local}
bounds the variation on a simplex. For $s=2$, affine interpolation
reproduces the linear Taylor term and the remainder is bounded by
$C\Delta$ times the squared mesh width. On a regular mesh, rounding
adds at most $C\eta$ divided by mesh width to the Lipschitz constant.
We obtain
\begin{equation}
 \|r_I-U_I\|_\infty\le\eta,\quad
 \Lip(r_I)\le\kappa\Delta,\quad
 \#\text{ nodal values}\le C(\Delta/\eta)^{d/s}.
 \label{eq:mesh}
\end{equation}

This already gives the two simpler upper bounds. For the final map, use
$\Delta=1$ and $\eta=\eps$. Set $g(x,0)=r_{[0,1]}(x)/h$ and use zero
thereafter. For the field, interpolate in space on a mesh of width
$c\eps^{1/s}$ at times spaced by $c\eps$, using the nearest time sample.
Spatial interpolation, time variation and rounding each cost at most
$\eps/3$ in error for small enough $c$ and rounding step $c\eps$.
Each nodal value costs $O(\log(1/\eps))$ bits.

\paragraph{Sharing intervals across prefixes.}
Choose a fixed dyadic block length $\Delta_0$ with
$e^{\kappa\Delta_0}-1\le1/5$. Within each block store $\id+r_I$ for
every dyadic subinterval down to length $\delta\asymp\sqrt{\eps}$,
including the block itself. To obtain $Q_j$, compose the maps of all
completed blocks followed by the largest available dyadic intervals,
in time order, covering the rest of $[0,j\delta]$. This uses at most
$m=\Delta_0^{-1}+\log_2(\Delta_0/\delta)$ maps with total duration at
most one.

Each factor is invertible by contraction \citep{behrmann2019invertible}.
Its forward and inverse Lipschitz constants are bounded by
$1+\kappa\Delta$ and $(1-\kappa\Delta)^{-1}$, respectively. Both products
are uniformly bounded since the durations sum to at most one. Replacing
one factor at a time by its exact counterpart gives total error at most
$Cm\eta$. Set $\eta=c'\eps/m$ for sufficiently small $c'$.

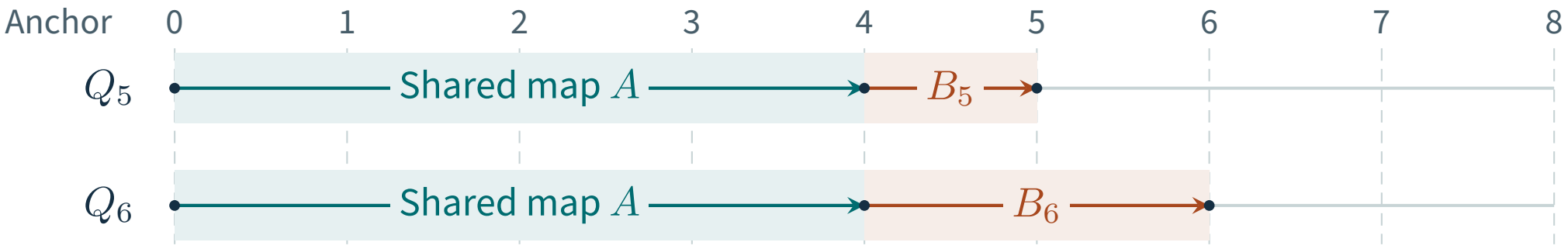
\begin{figure}[htbp]
\centering
\begin{tikzpicture}[x=1.47cm,y=1cm, font=\small\sffamily, text=Ink]
  \definecolor{Rust}{HTML}{A7471D}
  \foreach \i in {0,...,8}{
    \draw[Hairline,densely dashed] (\i,.34)--(\i,-1.33);
    \node[above,text=Slate,font=\footnotesize\sffamily] at (\i,.33) {\i};
  }
  \node[anchor=east,text=Slate,font=\footnotesize\sffamily] at (-.27,.57) {Anchor};
  \foreach \j/\y in {5/0,6/-1}{
    \node[anchor=east] at (-.14,\y) {$Q_{\j}$};
    \draw[Hairline,line width=.75pt] (\j,\y)--(8,\y);
    \fill[Teal!10] (0,\y-.30) rectangle (4,\y+.30);
    \draw[Teal,thick,->,>=stealth] (0,\y)--(4,\y);
    \node[fill=Teal!10,inner sep=2pt,text=Teal] at (2,\y) {Shared map $A$};
    \fill[Rust!10] (4,\y-.30) rectangle (\j,\y+.30);
    \draw[Rust,thick,->,>=stealth] (4,\y)--(\j,\y);
    \node[fill=Rust!10,inner sep=2pt,text=Rust] at ({(4+\j)/2},\y) {$B_{\j}$};
    \foreach \p in {0,4,\j} {\fill[Ink] (\p,\y) circle (1.3pt);}
  }
\end{tikzpicture}
\caption{The first eight intervals of a block. Both $Q_5=B_5\circ A$
and $Q_6=B_6\circ A$ use the same map $A$ up to anchor 4. To advance
from anchor 5 to 6, undo $B_5$ and apply the longer map $B_6$. The common
prefix cancels, giving $Q_6\circ Q_5^{-1}=B_6\circ B_5^{-1}$.}
\label{fig:dyadic}
\end{figure}

The shared history also makes the update stable. As
Figure~\ref{fig:dyadic} illustrates, any common prefix cancels in
$Q_{j+1}\circ Q_j^{-1}$. Cancel the maps of all blocks preceding the
one that contains $[\tau_j,\tau_{j+1}]$. The remaining compositions
$H_j,H_{j+1}$ each cover at most $\Delta_0$ units of time, even when
the second covers the whole block. Expanding the increments gives
$\Lip(H_i-\id)\le\prod_I(1+\kappa|I|)-1\le1/5$. Therefore
\[
 \Lip(R_j)=\Lip\bigl((H_{j+1}-H_j)\circ H_j^{-1}\bigr)
 \le (2/5)/(1-1/5)=1/2 .
\]
This gives the contraction needed in Proposition~\ref{prop:step}.

\paragraph{Counting the stored values.}
At scale $\Delta$ we store $1/\Delta$ maps. Multiplying by the cost per
map in~\eqref{eq:mesh} and summing bounds the number of nodal values by
\[
 S=C\eta^{-d/s}
 \sum_{\Delta=\Delta_0,\Delta_0/2,\ldots,\delta}\Delta^{d/s-1}.
\]
The largest intervals dominate when $d>s$ and the smallest when $d<s$.
At equality all scales contribute the same order. Substituting $\delta$
and $\eta$ yields $S\le C\eps^{-\beta}\polylog(1/\eps)$. The mesh, scales
and order are public and can be fixed independently of $L$ because a
sufficiently fine dyadic grid divides the same $\delta$. Only the rounded
nodal values depend on the target, at $O(\log(1/\eps))$ bits each.

\subsection{Building one finite network}
Time $t$ selects the maps that form $Q_j$ and $Q_{j+1}$. Working
backward from $y$ then gives the evaluator the slope it needs in
Proposition~\ref{prop:step}.

\paragraph{Selecting and composing maps.}
Regular simplicial hat functions have exact ReLU realizations of bounded
size for fixed $d$ \citep{he2018relufe}. First apply the completed blocks
in time order. Then work from coarse to fine within the current block.
At each scale we need at most one interval, the left half of a larger
one. We select this half when it ends and replace it with the whole
interval when the other half ends. In Figure~\ref{fig:dyadic}, $B_5$
gives way to $B_6$ at anchor 6.

To switch on at time $b$, use a ReLU ramp from zero to one on $[b-h/4,b]$.
This gives the exact indicator on the sampled grid. Subtract a second
switch to turn the interval off. For $|v|\le B$ and a binary selector $p$,
two ReLUs suffice to pass on the chosen value or return zero.
\[
 [v-B(1-p)]_+-[-v-B(1-p)]_+=pv.
\]
Evaluate all candidates at a level in parallel and sum the selected
displacements. A forward query thus uses each stored interval circuit at
most once. For $Q_{j+1}$ shift the clock by
$\delta$, capped at one. The fraction $\theta=t/\delta-\sum_b
\mathbf 1_{\{t\ge b\}}$ uses only the internal anchor times $b$, for $t<1$.
There are $O(1/\delta)$ switches for this fraction and $O(1/\delta)$
intervals in the whole tree.

\paragraph{Computing the inverses.}
Process the selected factors in reverse order. For each inverse solve
$z=y-r_I(z)$ by $n$ iterations from $y$, using the same gates to select
the displacement at each iteration. The contraction ratio is at
most $q=\kappa\Delta_0<1$. The first displacement is uniformly bounded.
The product bounds above give error at most $Cmq^n$ for a prefix inverse,
hence also for the resulting $R_j$. The outer solve
$z=y-\theta R_j(z)$ contracts by $1/2$. Use $T$ iterations with scalar
multiplications accurate to $\mu$ on bounded inputs, each realizable by
$O(\log(1/\mu))$ ReLU operations \citep{yarotsky2017error}. All residuals
are globally bounded by construction. Products of displacements with
$\theta$ can therefore use a fixed range. Geometric summation and the
final division by $\delta$ bound the velocity error by
\[
 C\delta^{-1}\bigl(2^{-T}+mq^n+\mu\bigr).
\]
Choose $n,T=O(\log(m/(\delta\eps)))$ sufficiently large and
$\mu\le c''\delta\eps$. This yields any prescribed small constant times
$\eps$ for the velocity error. Proposition~\ref{prop:step} and the
interpolation estimate now give~\eqref{eq:path}.

\paragraph{Counting copies and precision.}
Unrolling these iterations, including all copies, uses
$U\le C(S+1/\delta)\polylog(L/\eps)$ sparse coefficients and scalar
operations per call, at depth $D=\polylog(L/\eps)$. Coefficient magnitudes
are bounded by some $W$ with $\log(2+W)=\polylog(L/\eps)$, since meshes,
clock widths and multiplication tolerances have reciprocals polynomial
in $L/\eps$. On a fixed buffer around the paths, each layer amplifies
the maximum magnitude by at most $O(1+UW)$ including its bias. The
same layerwise estimate for rounding errors, allowing for the sizes of
all intermediate values, bounds total error by
$2^{-b}(2+U+UW)^{O(D)}$ for $b$ fractional bits. Thus
$O(\log(L/\eps)+D\log(2+U+UW))$ bits per number suffice for range and
precision. Choose the rounding error in the velocity and in each outer
update to be at most $c\eps/L$ apiece. In the coordinates of
Proposition~\ref{prop:step}, update errors contribute at most $Cc\eps$
over at most $L$ calls. This estimate holds up to and including the first
step leaving the buffer, since it uses only the preceding input to the
network. With a fixed positive margin around the ideal paths and small
$\eps$, no such exit occurs. Graph indices take $O(\log U)$ bits apiece. Since
$\beta>1/2$, this proves the separate serialization and work bounds,
completing Theorem~\ref{thm:rate}.

\section{What additional depth changes}
When $d=1$ and $s=2$, retaining the path for later readouts raises
the worst-case bit exponent from $1/2$ to $3/4$. For $d\ge s$ the
endpoint and path exponents agree (Theorem~\ref{thm:rate}). Both regimes
need order $\eps^{-1/2}$ calls with one call per linear segment
(Proposition~\ref{prop:calls}). For work per call we give an upper bound.

Flow maps advance states between times \citep{boffi2025flowmap}.
Hierarchical methods combine step lengths \citep{liu2022hierarchical},
and anchor methods factor maps through a common time
\citep{stelter2026anchor}. \citet{li2026sanode} approximate continuous
trajectories under stronger joint regularity assumptions.

For our discrete path we use multiscale interpolation
\citep{bungartz2004sparse}. When $d=1$ and $s=2$, embedding prefix maps in
a mixed smoothness class also gives the unrestricted upper exponent $3/4$
by \citet[Theorem 1.8]{temlyakov2016entropy}. Execution requires care
with inverses. Even $x+\zeta\sin(x/\zeta^2)$, within $\zeta$ of the
identity, folds the line for $0<\zeta<1$.

\paragraph{Holding the number of calls fixed.}
Appendix~C of our longer report, \emph{Residual Layers and Flow Calls
Along a Common Path}, studies the order effect in Section~\ref{sec:execute}
numerically. For each of six planar paths with 128 linear segments
we kept the ReLU network fixed and made 256 calls. In units of $1/512$,
repeating $(1,3)$ or $(3,1)$ visits every knot. Repeating $(1,1,3,3)$
or $(3,3,1,1)$ skips 64. On one path the maximum node error relative
to the stored polygon was about twice as large for one grouped schedule
as for the other. Exact relative maps removed the node error up to
rounding, but linear interpolation still missed the skipped bends.

\clearpage
\subsection{How an identity shortcut can support greater depth}

A residual block $x\mapsto x+r_k(x)$ passes its input through unchanged
when $r_k=0$. It can also contribute a small part of a finite change
spread over many blocks. We assume an identity shortcut at fixed width
with no further activation on the sum.

\paragraph{Propagation through many layers.}
Along a trajectory where the derivatives exist, suppose
$\|Dr_k(x_k)\|_2\le\rho_k\le q<1$. Let $J$ be the Jacobian from
$x_i$ to $x_j$ and $S=\sum_{k=i}^{j-1}\rho_k$. Each factor $I+Dr_k$
changes the length of any unit vector to a value in
$[1-\rho_k,1+\rho_k]$ by the triangle inequality. Thus
\[
 e^{-S/(1-q)}\le \prod_{k=i}^{j-1}(1-\rho_k)
 \le \sigma_{\min}(J)\le \sigma_{\max}(J)
 \le \prod_{k=i}^{j-1}(1+\rho_k)\le e^S,
\]
where $\log(1-u)\ge-u/(1-q)$ and $\log(1+u)\le u$ for $0\le u\le q$.
For a loss at $j$ with nonzero state gradient $p_j$, the norm ratio
$\|J^\top p_j\|/\|p_j\|$ lies in the same interval.

For $r_k=h_k f_k$ with $h_k>0$, $\sum h_k=T$, $\Lip(f_k)\le K$
and $K\max h_k\le q$, take $\rho_k=Kh_k$. Then $S\le KT$ independently
of depth. In~\eqref{eq:ref} this gives bounds $e^{-2}$ and $e$ for
$L\ge2$. Small derivatives per layer alone are insufficient. Repeating
$r_k(x)=cx$ with fixed $0<c<1$ amplifies by $(1+c)^L$.

\paragraph{What finer steps can improve.}
Fix $f\in\F_{d,s}$ and compare~\eqref{eq:ref} with the continuous
solution $\dot x=f_t(x)$ from the same input. In time $u$ the state
moves by at most $u$, so the velocity changes by at most $2u$.
Integrating gives a local Euler error at most $h^2$. Hence the state
error $E_k=\|\Phi_k(a)-x(t_k)\|$ satisfies
\[
 E_{k+1}\le(1+h)E_k+h^2,\qquad
 E_k\le h\big((1+h)^k-1\big)\le(e-1)/L .
\]
Increasing $L$ therefore improves this accuracy bound while the
propagation bounds stay fixed.

For diffeomorphisms, the chain rule in~\eqref{eq:compose} gives
$DT_{i,j}(\Phi_i(a))=D\Phi_j(a)[D\Phi_i(a)]^{-1}$.
Exact subdivision leaves this Jacobian unchanged. Finer Euler steps
can reduce numerical amplification. For the planar field $\omega Qx$
with $Q$ a quarter turn, outside our class, the flow preserves lengths.
Since $(I+h\omega Q)^\top(I+h\omega Q)=(1+h^2\omega^2)I$, over a
unit interval $L$ equal Euler steps multiply every length by
$(1+\omega^2/L^2)^{L/2}\le e^{\omega^2/(2L)}$, which tends to one.

\paragraph{Accuracy of derivatives.}
Theorem~\ref{thm:rate} controls states. Even within $\F_{1,1}$,
derivatives can differ at a fixed input as path error tends to zero.
Let $\psi$ be odd with $\psi(x)=\max\{0,\min\{x,1-x\}\}$ for $x\ge0$.
For $n\ge1$, $f_n(x,t)=\psi(nx)/(2n)$ moves any input by at most
$1/(4n)$ over any prefix since $\|\psi\|_\infty=1/2$. Yet zero stays
fixed and $\psi'(0)=1$, so the final derivative there is
$(1+1/(2L))^L\ge3/2$. The zero field gives derivative one.

\paragraph{Learning the parameters.}
Even identical state Jacobians allow different training speeds. Compare
$x_{k+1}=x_k+\theta_k/L$ with a shared parameter $\theta_k=\phi$.
At matching values both paths agree and every state Jacobian is one.
The final state has derivative $1/L$ in each separate parameter and
one in $\phi$. For error $e=x_L-y$ and loss $e^2/2$, one Euclidean
gradient step of size $\eta$ gives
\[
 e^+_{\rm separate}=(1-\eta/L)e,\qquad
 e^+_{\rm shared}=(1-\eta)e.
\]
Multiplying the separate learning rate by $L$ removes the difference.
Stable propagation alone gives no guarantee of fast optimization.

\paragraph{Which changes reach a readout.}
Even when $Jv\ne0$, a later reading can ignore the change in direction $v$.
For differentiable $T_{i,j}$ on an open convex set and linear readouts
$P_i,P_j$, the value $P_jT_{i,j}(x)$ depends only on $P_ix$ exactly when
$P_jDT_{i,j}(x)v=0$ for every $x$ and $v\in\ker P_i$.
Necessity follows by varying $x$ along $v$. Conversely, the derivative
vanishes along the segment between any two states with the same $P_ix$,
so their later readings agree.

\clearpage
\section{Finding an operation at a higher level of abstraction}
\label{sec:learn}

Our solver can cross several layers in one call while carrying the full
state. A learner forming a higher level of abstraction needs to discover
when it can continue from a simpler description.

Consider two layers outside our field class that keep $r$ fixed and
add $1/2+r$ and $1/2-r$ to $z$ in turn. A change in $r$ persists in
the full state. The derivative of $z$ with respect to the initial $r$
is one after the first layer and zero after the pair. At the end of
each pair the learner can repeat $z\mapsto z+1$ from $z$ alone.

\begin{figure}[ht]
\centering
\begin{tikzpicture}[x=2.42cm,y=1.52cm,font=\footnotesize\sffamily,
  text=Ink,line join=round,line cap=round]
  \definecolor{Rust}{HTML}{AD4A1B}
  \foreach \shift/\titletext in {0/{(a) Same start and finish},7.5/{(b) Same halfway value}}{
    \begin{scope}[xshift=\shift cm]
      \node[anchor=west,font=\small\bfseries\sffamily] at (-.31,1.86) {\titletext};
      \foreach \i/\step in {0/Start,1/Halfway,2/Finish}{
        \draw[Hairline] (\i,-.10)--(\i,1.6);
        \node[below,text=Slate] at (\i,-.12) {\step};
      }
    \end{scope}
  }
  \foreach \shift/\a/\b/\d in {0/0/0.25/1,7.5/0.5/0.75/1.5}{
    \begin{scope}[xshift=\shift cm]
      \draw[Teal,line width=1.08pt] (0,0)--(1,.75)--(2,1);
      \draw[Rust,line width=1.08pt,dashed] (0,\a)--(1,\b)--(2,\d);
      \foreach \pt in {(0,0),(1,.75),(2,1)} \fill[Teal] \pt circle(1.65pt);
      \foreach \pt in {(0,\a),(1,\b),(2,\d)} \fill[Rust] \pt circle(1.65pt);
      \node[left] at (0,0) {$0$};
      \node[right] at (2,1) {$1$};
      \node[above,fill=white,inner sep=1.3pt,yshift=3pt] at (1,.75) {$0.75$};
    \end{scope}
  }
  \fill[Ink] (0,0) circle(1.8pt);
  \fill[Ink] (2,1) circle(1.8pt);
  \node[below,fill=white,inner sep=1.3pt,yshift=-3pt] at (1,.25) {$0.25$};
  \begin{scope}[xshift=7.5cm]
    \fill[Ink] (1,.75) circle(1.8pt);
    \node[left] at (0,.5) {$0.5$};
    \node[right] at (2,1.5) {$1.5$};
  \end{scope}
\end{tikzpicture}
\caption{The solid line uses $r=1/4$ and the dashed line $r=-1/4$.
(a) From $z=0$ both runs finish at $1$. (b) From $z=0.75$ halfway
through, one run finishes at $1$ and the other at $1.5$.}
\label{fig:steps}
\end{figure}
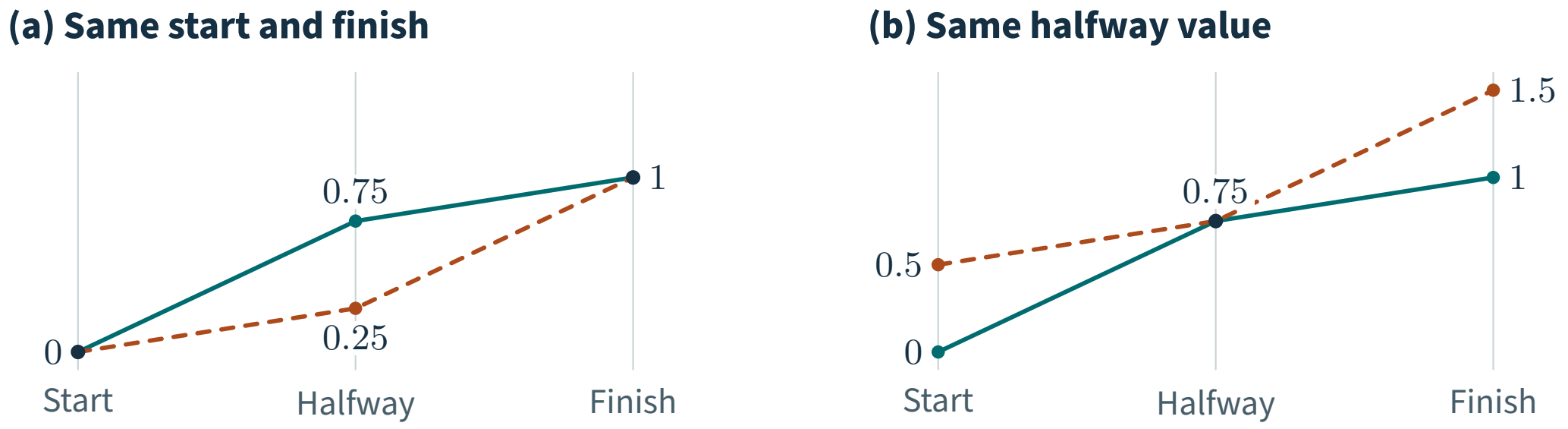

\subsection{Predicting a later reading from fewer coordinates}
At depth $k$ a readout $q_k$ gives the learner
$Z_k(a)=q_k(\Phi_k(a))$. The reading at $i$ determines the one at
$j$ exactly when any two inputs that agree under the earlier readout
also agree under the later one,
\begin{equation}
 Z_i(a)=Z_i(b)\ \Longrightarrow\ Z_j(a)=Z_j(b)
 \qquad\text{for all inputs }a,b .
 \label{eq:descend}
\end{equation}
This condition makes $A_{i,j}(Z_i(a))=Z_j(a)$ well defined.
The resulting operations compose on reachable states without any
inversion, $A_{j,k}\circ A_{i,j}=A_{i,k}$. When a concrete segment
map $T_{i,j}$ exists, the two levels are related by
\[
 q_j\circ T_{i,j}=A_{i,j}\circ q_i .
\]
In Figure~\ref{fig:steps}a, the two runs diverge and then agree
again on $z$. A learner can follow $z$ from one complete pair to
the next. Suppose instead that it takes over halfway through and
must decide whether the final value will exceed $1.25$. Even an
exact reconstruction of Figure~\ref{fig:steps}b leaves that decision
undetermined from $z=0.75$ alone. Retaining $r$ resolves it.

\paragraph{Learning a rule after compression.}
Fix a coordinate to predict at depth $j$. Let a learner choose an
earlier depth $i$, a subset of coordinates there and a $K$-Lipschitz
predictor on that subset. With path error at most $\eps$, the input
and target each move by at most $\eps$. Thus the mean absolute error
on the same runs changes by at most $(K+1)\eps$ for every candidate.
Applying this bound to the minimizer on each path, the rule chosen
on the stored path has excess error at most $2(K+1)\eps$ on the
original runs. This comparison concerns the runs used for selection.

On the two equally weighted runs in Figure~\ref{fig:steps}b, any rule
using only the midpoint $z$ incurs mean absolute error at least $1/4$.
The rule $z\mapsto z+1$ from the start has zero error. For $K=1$
each error changes by at most $2\eps$, so the latter rule still has
smaller error on the stored path when $\eps<1/16$.

\paragraph{Pairing observations across depths.}
Let $r$ take values $\pm d$ with equal probability across inputs.
The two increments on each run sum to one. Pairing the first with
the second from an independent run preserves both marginal distributions
but raises the variance of the sum from zero to $2d^2$. The original
pairing reveals how one step compensates for the other.

\clearpage
\subsection{Discovering a useful coordinate from paired states}

We can also learn the readout from pairs of states $X,Y$. Fitting
a linear operator to paired snapshots appears in dynamic mode
decomposition \citep{tu2014dmd}. Here we use the residuals to find
which readings of $Y$ an affine rule on $X$ can predict exactly.

Write $\mu_X,\mu_Y$ for the means and $C_{YX}$ for the cross-covariance
$\mathbb E[(Y-\mu_Y)(X-\mu_X)^\top]$, with the same convention for
other pairs. Assume finite second moments and invertible $C_{XX}$. Set
\[
 B=C_{YX}C_{XX}^{-1},\qquad
 S=C_{YY}-C_{YX}C_{XX}^{-1}C_{XY}.
\]
\begin{proposition}[Recovering affine predictions]\label{prop:paired}
A scalar $v^\top Y$ is an affine function of $X$ almost surely if and
only if $v\in\ker S$. For such a $v$ the learner can use the rule
\[
 v^\top Y=v^\top\mu_Y+v^\top B(X-\mu_X).
\]
\end{proposition}
\begin{proof}
The residual $R=Y-\mu_Y-B(X-\mu_X)$ is centered, is uncorrelated with
$X$, and has covariance $S$. Thus $v^\top R$ is orthogonal in mean
square to every affine predictor. The minimum mean squared error is
$\mathbb E[(v^\top R)^2]=v^\top S v$, which vanishes exactly on $\ker S$.
\end{proof}

\paragraph{Using the same reading again.}
Suppose $X,Y$ have equal dimension and $v\in\ker S$. An affine update
on $v^\top X$ alone gives $v^\top Y$ almost surely if and only if
$B^\top v\in\operatorname{span}\{v\}$. Invertibility of $C_{XX}$ makes
the slope unique.
In the two-layer example let $X=(z,r)^\top$ have nonsingular covariance.
Both the first layer and the pair give $S=0$, but the slopes for predicting
$z$ are $(1,1)^\top$ and $(1,0)^\top$. Only the pair admits an affine update on $z$ alone.

\paragraph{Finding the height the ball will reach.}
A robot tosses a ball vertically. It records height and squared
velocity $X=(x,w^2)^\top$ and makes a second reading $Y$ after time
$\delta>0$. Under gravity $\gamma$ without drag,
\[
 Y=X+
 \begin{pmatrix}-\gamma\delta^2/2\\ \gamma^2\delta^2\end{pmatrix}
 +\delta w\begin{pmatrix}1\\-2\gamma\end{pmatrix}.
\]
Suppose $w$ has positive residual variance after affine prediction
from $X$. Only the last term contributes to the residual, so $S$
has rank one with kernel spanned by $(2\gamma,1)^\top$. Normalizing
the height coefficient to one gives
\[
 H=x+\frac{w^2}{2\gamma}.
\]
Four noiseless pairs suffice in this model, even without observing
the peak or knowing $\gamma$. Take $(x,w)=(0,1),(0,2),(0,3),(1,1)$
and choose $\delta$ short enough that all four balls are still rising.
The columns $1,x,w^2,w$ are linearly independent, so the empirical
$C_{XX}$ is invertible and $w$ has a nonzero residual.

Here the same reading works throughout flight, since substitution
gives $2\gamma Y_1+Y_2=2\gamma X_1+X_2$. At the peak $w=0$, so
$H$ is the height the ball reaches. At a hand waiting at height
$c<H$ the descending speed is $\sqrt{2\gamma(H-c)}$. The time from
release, $(u+\sqrt{2\gamma(H-c)})/\gamma$, also depends on release
speed~$u$.

We supplied squared velocity as a candidate. The flight law extends the
relation beyond these trials. Even small errors can change $\ker S$,
so the path bound alone cannot ensure exact recovery.

To make $H$ a choice, the robot would need to learn how to adjust its
lift to reach a requested peak from different grips. It could then
vary the peak while keeping the grip fixed to study the catch. How
a learner acquires that ability remains open.

\paragraph{AI assistance.}
openai codex assisted with research design, proofs, literature review,
implementation, numerical studies for the longer manuscript and writing.
The author is responsible for the claims and manuscript.

\clearpage
\bibliographystyle{plainnat}
\bibliography{refs}
\end{document}